\documentclass[11pt]{article}
\usepackage{amsmath}
\usepackage[preprint]{acl}

\usepackage{booktabs}
\usepackage{times}
\usepackage{latexsym}

\usepackage{cuted}
\usepackage{caption}

\usepackage[T1]{fontenc}

\usepackage[utf8]{inputenc}
\usepackage{hyperref}
\usepackage{float}

\usepackage{microtype}

\usepackage{inconsolata}

\usepackage{xcolor}
\usepackage{tcolorbox}

\newtcolorbox{runningbox}[2][]{
    width=\linewidth,
    colback=#2!5,
    colframe=#2!65!black,
    boxrule=0.55pt,
    arc=2pt,
    left=4pt,
    right=4pt,
    top=3pt,
    bottom=3pt,
    boxsep=1pt,
    before skip=0pt,
    after skip=0pt,
    #1
}

\usepackage{graphicx}
\usepackage{tcolorbox}

\title{Generating Data for Evidence-Grounded Scientific Question Answering}

\author{
  José Matos$^{1,2}$ \quad Catarina Silva$^{1,2}$ \quad Hugo Gonçalo Oliveira$^{1,2}$ \\
  $^{1}$CISUC, LASI, Portugal \\
  $^{2}$DEI, University of Coimbra, Portugal \\
  \texttt{\{josematos, catarina, hroliv\}@dei.uc.pt}
}

\begin{document}
\maketitle
\begin{abstract}
Large Language Models may generate plausible yet unsupported scientific answers when the available evidence is incomplete or insufficient. We introduce a data generation pipeline for \textit{evidence-grounded scientific QA}. The pipeline generates scientific questions, retrieves supporting passages, assigns question-level groundability for questions, and samples structured reasoning traces and answers which are subsequently filtered through consistency-based selection. Applied to a European Portuguese (pt-PT) scientific corpus, the pipeline produced 17,921 instances spanning various scientific fields. We use the resulting dataset to
fine-tune AMALIA, a 9B-parameter pt-PT language model, and evaluate it on a held-out set of 300 questions. Compared with the base model, the fine-tuned version substantially improves format correctness from 0.220 to 0.997, evidence support from 0.028 to 0.767, and limit recognition from 0.347 to 0.473. However, reasoning under partial evidence remains challenging, as the model produces the expected bounded answer for only 32.6\% of partially groundable questions. These findings demonstrate that synthetic, document-grounded supervision can substantially improve structured and evidence-linked scientific QA in a relatively compact model, while also highlighting the need for better handling of incomplete evidence.
\end{abstract}

\section{Introduction}

The use of Large Language Models (LLMs) to search, summarize, and analyse scientific literature is increasing \cite{zhengAutomationAutonomySurvey2025a}. However, their usefulness in the domain is limited by their tendency to produce plausible yet unsupported or factually incorrect claims \cite{zhaoSurveyLargeLanguage2025, huangSurveyHallucinationLarge2025c}. When employing LLMs in a scientific setting, such errors prove more consequential as they could directly influence how researchers interpret certain findings or make subsequent decisions based on them.

A way to mitigate this is by providing the model with relevant passages retrieved from external knowledge sources at inference time, which is known as Retrieval-Augmented Generation (RAG) \cite{lewisRetrievalaugmentedGenerationKnowledgeintensive2020}. However, access to retrieved evidence does not always guarantee that the new knowledge is sufficient to answer a question, nor that the model's response will remain faithful to the passage. An effective
scientific question-answering (QA) model should therefore do more than always attempt to generate a plausible answer using retrieved knowledge.  It should recognize the limits of the available evidence, restrict its response to supported information, and abstain from answering components of the question that cannot be justified \cite{rajpurkarKnowWhatYou2018, kamathSelectiveQuestionAnswering2020}.


Adding to this challenge, most advancements take primary focus on the English language, thus leaving others underrepresented \cite{blasiSystematicInequalitiesLanguage2022}. 
For European Portuguese (pt-PT) in particular, the recent appearance of open-source LLMs \cite{simplicioAMALIAFullyOpen2026, martinsEuroLLMMultilingualLanguage2025, lopesGlorIAGenerativeOpen2024a} motivates further application. 

To address this gap, we introduce a synthetic data generation pipeline that operates directly over real scientific documents and constructs evidence-grounded scientific QA samples. We then apply it on a pt-PT scientific corpus, and with the resulting dataset, fine-tune AMALIA, a pt-PT focused LLM \cite{simplicioAMALIAFullyOpen2026}. The trained model receives both a question and evidence and must reason through the available passages to infer the appropriate response behaviour from the evidence itself. Finally, we evaluate the model, paying attention to aspects such as: format correctness, evidence support and validity, limit recognition, and final answer quality.

Our contributions include: 1) A novel synthetic data generation pipeline for scientific QA instances directly anchored in real documents; 2) A new dataset for evidence-grounded scientific QA in pt-PT, which is, to our knowledge, the first resource targeting this setting for the language; and 3) An empirical study adapting a pt-PT focused LLM to assess the utility of the generated supervision.


\section{Related Work}

\textbf{Scientific QA} has traditionally been evaluated through
exam-style benchmarks such as ScienceQA
\cite{scienceQAluLearnExplainMultimodal2022}, SciBench
\cite{wangSCIBENCHEvaluatingCollegelevel2024}, and GPQA
\cite{rein2024gpqa}. Although effective for testing scientific
knowledge, these benchmarks do not typically require answers to be
explicitly supported by literature passages. More recently,
\citet{asaiSynthesizingScientificLiterature2026b} proposed retrieving passages
from large scientific-paper collections to generate grounded,
long-form answers and introduced ScholarQABench for evaluating
scientific literature synthesis across domains.

\textbf{Synthetic instruction data} is widely used to distill
capabilities, including reasoning, from stronger teachers into smaller
models. In scientific QA, T-SciQ
\cite{wangTSciQTeachingMultimodal2024} generates reasoning traces by
conditioning a teacher on known correct answers, while SciQAG
\cite{wanSciQAGFrameworkAutoGenerated2024} creates and evaluates
open-ended QA pairs from scientific papers across domains.
Source2Synth \cite{lupidiSource2SynthSyntheticData2025}, building on
work that incorporates explicit citations into model rationales
\cite{jiChainofThoughtImprovesText2024}, generates synthetic
fine-tuning data from real-world sources to support factual
verification and induce citation behaviour. Together, these approaches
demonstrate the value of grounding synthetic supervision in existing
data.

\textbf{Answerability, refusal, and evidence faithfulness} are
complementary dimensions of QA instances and model behaviour. Prior
work generally distinguishes answerable from unanswerable questions
given a context \cite{rajpurkarKnowWhatYou2018}, whereas \textsc{mt}RAG
\cite{katsisMtRAGMultiTurnConversational2025} additionally considers
partial answerability. In non- or partially answerable RAG settings,
models should selectively refuse rather than generate unsupported
content. \citet{muhamedRefusalBenchGenerativeEvaluation2026} show that
selective refusal is trainable through targeted alignment, including
refusal-oriented post-training, while
\citet{jainKnowingWhatsMissing2026} find that reasoning explicitly
about missing information can provide a more reliable implicit signal
of evidence sufficiency. We believe these dimensions are interconnected, as reliable
models should identify what the evidence supports, constrain their
answers accordingly, and expose any knowledge gaps. Our approach
distinguishes fully, partially, and non-groundable question-evidence
pairs and looks to generate supervision with the corresponding response
behaviour.


The \textbf{Portuguese NLP ecosystem} remains under-resourced relative to English
\cite{blasiSystematicInequalitiesLanguage2022}, particularly for
pt-PT in training and evaluation resources
\cite{alvesInformationTheoryLinguistic2025a,
ferreiraP3B3MultiTurnConversational2026}. Portuguese models such as
GlórIA and Gervásio
\cite{lopesGlorIAGenerativeOpen2024a,santosAdvancingGenerativeAI2024},
multilingual initiatives such as EuroLLM
\cite{martinsEuroLLMMultilingualLanguage2025}, pt-PT focused models such
as AMALIA \cite{simplicioAMALIAFullyOpen2026}, and language-specific
sentence encoders \cite{gomesOpenSentenceEmbeddings2024} provide
increasingly suitable foundations to build upon. CorEGe-PT
\cite{kuhn-etal-2026-corege} additionally supplies a large collection
of open-access Portuguese scholarly documents for scientific-language
applications. Prior pt-PT scientific QA work
\cite{matos-etal-2026-benchmarking} evaluated RAG configurations on
Global MMLU Lite \cite{singhGlobalMMLUUnderstanding2025}, a
multiple-choice scientific benchmark. We extend this setting to
open-ended generation with rationales and answers explicitly grounded
in authentic pt-PT scientific documents.

\section{Task Definition}
\label{sec:task_definition}

We formulate our task as \textit{evidence-grounded scientific QA}, looking to mimic a real production environment such as a scientific literature discovery and analysis tool. 

Given a scientific question $q$ and a set of $m$ retrieved evidence passages
$E_q = \{e_1, e_2, \ldots, e_m\}$
the model generates a reasoning trace $\hat{r}$ and final answer $\hat{a}:(\hat{r}, \hat{a}) = f(q, E_q)$, both of which must remain faithful to $E_q$.

During dataset construction, each $(q, E_q)$ is assigned a groundability label $g_q$, representing the extent to which the question can be answered using only the supplied evidence. We define three possible values:

\begin{itemize}
\setlength{\itemsep}{0pt}
\setlength{\parsep}{0pt}
\setlength{\parskip}{0pt}
    \item \texttt{groundable}: $E_q$ supports a complete answer to $q$;
    \item \texttt{partially\_groundable}: $E_q$ supports only part of the requested answer;
    \item \texttt{non\_groundable}: $E_q$ does not support a substantive answer to $q$.
\end{itemize}



The label $g_q$ is neither provided to nor predicted by the model. Instead, the model must infer the appropriate response behaviour: answer completely, answer only supported components while identifying knowledge gaps, or abstain and report insufficient evidence. During evaluation, $g_q$ defines the expected limit-recognition behaviour.

\section{Dataset Construction}
\label{sec:pipeline_main}

In this section, we cover all stages of the proposed synthetic data generation pipeline.

\subsection{Pipeline Overview}

We construct synthetic training and evaluation instances for \textit{evidence-grounded scientific QA} directly from scientific documents.

\begin{figure*}
    \centering
    \includegraphics[width=\linewidth]{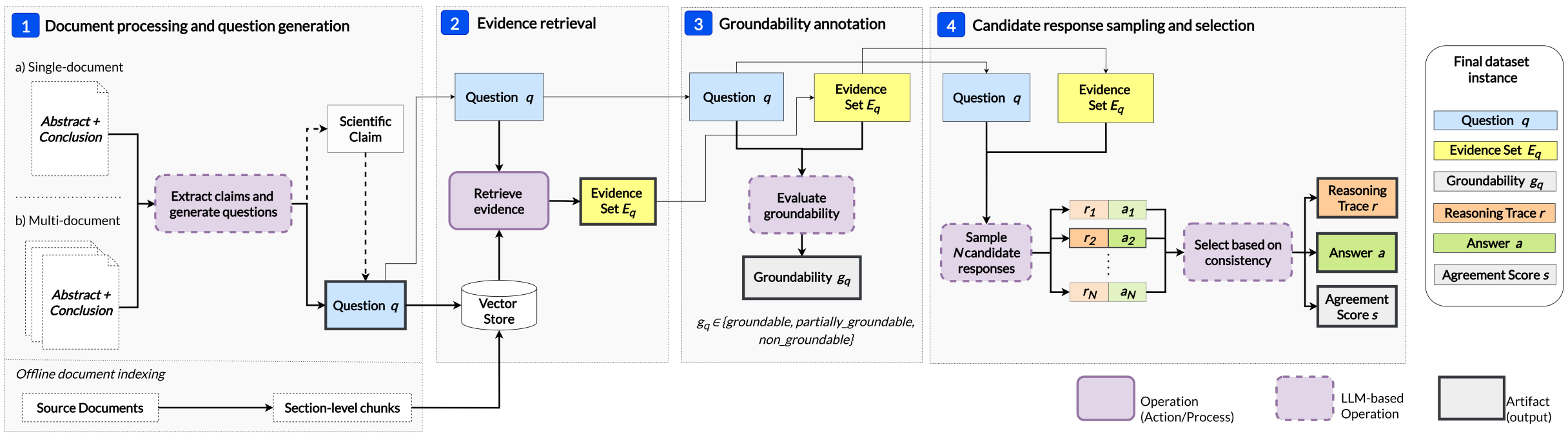}
    \caption{
\textbf{Overview of the synthetic dataset construction pipeline}. Dashed boxes denote LLM-based operations. Detailed explanations of each stage and operation are given in Section \ref{sec:pipeline_main}.
}
    \label{fig:openscireason}
\end{figure*}

Figure~\ref{fig:openscireason} summarizes the pipeline. Given a
document or topical document cluster, an LLM extracts scientific
claims and generates related questions. Each question is used to
retrieve evidence, after which an LLM annotator determines whether
the evidence supports a complete, partial, or no answer. Finally,
multiple reasoning--answer candidates are sampled and
consistency-selected, yielding a target response and agreement score.




\subsection{Document Processing}

The pipeline is language-portable by design, although the experiments in this work focus specifically on pt-PT. We leverage documents from the CorEGe-PT\footnote{\url{https://huggingface.co/datasets/amalia-llm/CorEGe-PT}} corpus \cite{kuhn-etal-2026-corege}, which comprises over 32,000 open-access scientific documents in Portuguese. All manuscripts, ranging from book chapters to PhD theses, were sourced from a large academic repository in Portugal and span various fields of science (FOS), of which we selected Engineering and Technology Sciences, Medical and Health Sciences, and Exact and Natural Sciences. 

CorEGe-PT's documents are available in Markdown format, having been converted from their original PDF files using Docling\footnote{\url{https://github.com/docling-project/docling}}, which preserves the documents' section layout and allows selective processing of long manuscripts.

Many documents in the corpus, particularly MSc and PhD theses, extend to hundreds of pages \cite{kuhn-etal-2026-corege}. To limit the context required during question generation, we retain only documents for which both an abstract and a conclusion can be parsed. These sections tend to be highly information-dense representations of the document's objectives, methods, and findings, so we leverage them as input to the claim and question generation stage, as previous work has done \cite{asaiSynthesizingScientificLiterature2026b}. Documents that did not satisfy this requirement were simply excluded from the construction of this dataset. The total number of documents used in our work amounts to: 1,907 of the 4,255 in the Engineering and Technology field, 745 of the 2,442 in the Exact and Natural Sciences field, and 3,992 out of the 8,506 in the Medical and Health Sciences field. Most exclusions result from previously reported
encoding and layout errors that prevent reliable section parsing \cite{kuhn-etal-2026-corege}.

\subsection{Claim-Conditioned Question Generation}
\label{sec:question-generation}

We generate both single-document and multi-document questions. For single-document samples, the generation context consists of the abstract and conclusion of the respective document. For multi-document instances, we perform an intermediate step to normalize information from all abstracts and conclusions in the document cluster. This normalized representation consists of a JSON object that groups the components from each document: research problem, objectives, methodology, metrics, main findings, limitations, and future work. We impose a minimum cluster size of two documents and a maximum of eight, limiting the total generation context and reducing the risk of exceeding the LLM's context window. For simplicity, we form clusters of documents which have two or more overlapping keywords (available in the corpus metadata), however other approaches such as BERTopic \cite{grootendorstBERTopicNeuralTopic2022} may be used here.
Documents that are not grouped in a cluster are used for single-document samples. 

Given the generation context, an LLM jointly extracts between $N_1$ and $N_2$ scientific claims, and then generates between $N_3$ questions directly related to each claim. We use $N_1=1$, $N_2=2$, and $N_3=2$. Claim extraction and question generation are performed within a single generation pass. The model is instructed to generate questions that relate to the claim, but require consulting the remaining document content rather than the claim or the generation context. In multi-document samples, the generated questions may concern relationships, comparisons, or information that is distributed across several documents in the group.

By generating questions through this method instead of directly placing the full document or documents in context: 1) we minimize the irrelevant context required to generate a question and 2) the question may or may not be backed up by the content of the document. The latter is especially important as our objective is to also construct \texttt{partially\_groundable} and \texttt{non\_groundable} samples that serve as important refusal and limit recognition signals for the adapted model.

\subsection{Evidence Retrieval}
\label{sec:retrieval}

For single-document questions, we employ an Agentic RAG \cite{singhAgenticRetrievalAugmentedGeneration2026} approach with the goal of retrieving supporting evidence passages. We provide an LLM with the document's table of contents, constructed utilizing the Markdown file's inherent section structure (e.g., \texttt{\#\#}). The model has access to two different tools: 1) one to retrieve a certain section's textual content; 2) another to add a section to the supporting evidence set. The agent receives the table of contents, and then retrieves and assesses sections it may find to be relevant to the question, choosing to place them or not in $E_q$. We limit the interaction to a maximum of 6 turns to prevent exceeding the model's context window.

For multi-document questions and for dealing with clusters of large scientific documents, the same Agentic RAG would run into context issues. Therefore, for these types of samples, we perform a hybrid retrieval approach. For each sample (i.e., group of documents), an LLM generates between 3 and 8 retrieval queries, using the question and claim as context, and, for every document in the cluster, the top-3 chunks for each of the queries are retrieved. Then, we select up to 12 final evidence items for $E_q$.  Selected evidence is ranked based on embedding cosine similarity, while preferring evidence from at least 2 distinct documents in the cluster.

\subsection{Groundability Annotation}
\label{sec:groundability_annotation}

Given a question and evidence pair, an LLM annotator assigns a groundability label indicating the extent to which the question can be completely answered using only the knowledge in the retrieved evidence set. The annotator receives both the question and the retrieved passages, and has no access to external knowledge.
The three possible labels: \texttt{groundable, partially\_groundable}, and \texttt{non\_groundable} were defined in Section \ref{sec:task_definition}.

This annotation focuses on the answerability of the question solely in relation to the retrieved evidence, rather than to the complete scientific literature. We do not provide this label to the adapted model during training or inference.

Before entering candidate response generation, each sample contains a question $q$, an evidence set $E_q$, source metadata, and a groundability label $g_q$.

\paragraph{Human Validation.}
We asked an annotator\footnote{Engineering MSc student from our institution, not an author of this paper.} to attribute groundability labels to 90 different samples, 30 for each of the 3 groundability labels: 20 single-document, 10 multi-document, making sure to keep 10 for each of the FOS.

We report a Cohen's kappa of 0.233 between the annotator and the LLM judge, with exact agreement on 44 out of the 90 samples, suggesting a fair agreement \cite{landisMeasurementObserverAgreement1977}. When calculating a more forgiving agreement measure, given that adjacent disagreements are less detrimental than classifying a non-groundable sample as fully groundable or vice versa, we report a  quadratic weighted Cohen's kappa \cite{fleissEquivalenceWeightedKappa1973} of 0.426, indicating moderate agreement, with only 8 out of 90 two-level disagreements.

The measured agreement suggests that the decision boundaries between complete, partial, and non-groundability remain somewhat subjective. The higher weighted agreement and limited number of two-level disagreements confirm most disagreements concern adjacent labels. Nevertheless, groundability labels are to be interpreted as a method for automatically generated supervision and not expert gold annotations.

\subsection{Candidate Response Sampling and Selection}
\label{sec:sampling}

For each question-evidence pair $(q,E_q)$, we sample $N$ candidate responses, where $r_i$ is a structured reasoning trace and $a_i$ is the final answer. Candidate generation is conditioned only by the question and evidence. The groundability annotation $g_q$ is not included in the model input. Each response is generated according to the format in Figure~\ref{fig:promptNER}, with the reasoning trace composed of: question interpretation, identification and comprehension of relevant evidence, final answer construction, and verification of knowledge limits and uncertainty stages. This structure makes evidence use verifiable, although the generated rationale should not be interpreted as a faithful representation of the model’s internal process \cite{agarwalFaithfulnessVsPlausibility2024a, turpinLanguageModelsDont2023a}.

\begin{figure}[!htb]
\centering
\begin{tcolorbox}[
    colback=white,
    colframe=black!30,
    arc=4pt, 
    boxrule=0.2pt,
    left=6pt, 
    right=6pt,
    top=1pt,
    bottom=1pt,
    boxsep=1pt,
    width=\linewidth
]
\tiny
\texttt{\color{blue}<raciocinio>} \textit{(<reasoning>)}\\
\texttt{\color{black}1. Compreensão da pergunta} (\textit{Question comprehension)}\\
...\\
\texttt{2. Leitura e seleção da evidência} (\textit{Evidence reading and selection)}\\
...\\
\texttt{3. Construção da explicação} (\textit{Explanation construction)}\\
...\\
\texttt{4. Verificação de limites e incerteza} (\textit{Verification of limits and uncertainty)}\\
...\\
\texttt{\color{blue}</raciocinio>}

\texttt{\color{blue}<resposta>} \textit{(<answer>)}\\
\color{black}
...\\
\color{blue}
\texttt{</resposta>}
\end{tcolorbox}
\caption{\textbf{Response template with encouraged reasoning trajectory}. \textit{Italics} provide English translations.}
\label{fig:promptNER}
\end{figure}




\subsection{Universal Self-Consistency and Candidate Agreement}
\label{sec:usc}

Having generated $N$ candidate responses for each sample, one must be selected to serve as a target for our dataset. Self-Consistency \cite{wangSelfConsistencyImprovesChain2022} selects the most frequent answer obtained from multiple sampled reasoning traces. This is highly effective for tasks with short or deterministic answers. However, direct majority voting is not transferable to our open-ended task.

Therefore, we follow Universal Self-Consistency (USC) \cite{chenUniversalSelfConsistencyLarge2023}. Specifically, an LLM judge receives the $N$ candidate responses in randomized order and selects the candidate that best represents the most consistent response in the set. We extend the original USC method by also asking the judge to identify all other candidates that agree with the most consistent response selected.

We define the agreement score $s_q$ as $s_q = \frac{A_q}{N}$ where $A_q$ is the number of agreeing candidate responses, including the candidate itself. For our specific dataset, we use $N=5$, resulting in possible agreement values of $s_q \in \{0.2,0.4,0.6,0.8,1.0\}$.

The agreement score serves as a measure of consistency within response sampling rather than factual or scientific correctness, as multiple candidates may agree while sharing the same unsupported bias or error mode.



\section{Application to European Portuguese}

All LLM-based pipeline stages use Qwen3.5-27B-FP8 \footnote{\url{https://huggingface.co/Qwen/Qwen3.5-27B-FP8}}, which shows strong pt-PT alignment relative to other Portuguese varieties \cite{ferreiraP3B3MultiTurnConversational2026}. Appendix
\ref{app:prompts} provides all prompts and decoding configurations. To increase instruction diversity in the final dataset, we create six different instruction templates and four different ways of structuring evidence in the prompt. Other augmentations include explicit XML structure reminders and variations in the system prompt. We do not change or paraphrase the questions, evidence, or answers to minimize transformations on data derived from the original documents.

The pipeline produces 17,921 samples: 4,709 \texttt{groundable}, 10,782 \texttt{partially\_groundable}, and 2,430 \texttt{non\_groundable}. We retain the last category as supervision for recognizing insufficient evidence and avoiding
unsupported answers. Figure~\ref{fig:running_example} illustrates a \texttt{partially\_groundable} instance.

We split the data into 70/10/20 train, validation, and test partitions, keeping samples derived from the same document or cluster together to avoid leakage. By fixing this as the most important constraint, we then approximately preserve the distributions of FOS, evidence source type, groundability, and agreement score across splits.  All experiments were run on $2\times$NVIDIA RTX A6000 GPUs. The full dataset distribution is reported in Appendix \ref{app:dataset}.

\begin{figure}[t]
\centering
\scriptsize

\begin{runningbox}{blue}
\textbf{(a) Generated question $q$}

\smallskip
Entre as ferramentas de base lisa e estriada, que geometria minimiza a profundidade do defeito Hooking e como se correlaciona isso com a distribuição de tensão na região de recuo?
\end{runningbox}

\vspace{0pt}
{\normalsize$\downarrow$}
\vspace{0pt}

\begin{runningbox}{yellow}
\textbf{(b) Retrieved evidence $E_q$}
\hfill\textit{excerpts}

\smallskip
\textbf{[E1]}
\emph{[...] a base estriada [...] origina do lado de avanço uma
fenda em forma de gancho com uma curvatura mais acentuada e mais
profunda, enquanto, do lado de recuo, a fenda se propaga de forma
mais linear para a superfície da chapa superior.}

\smallskip
\textbf{[E2]}
\emph{De salientar que todos os provetes fraturam na chapa superior,
na região correspondente à extremidade do \textit{Hooking}, onde se
verifica uma concentração de tensões. [...] para a generalidade das
amostras a rutura ocorreu do lado do avanço.}
\end{runningbox}

\vspace{0pt}
{\normalsize$\downarrow$}
\vspace{0pt}

\begin{runningbox}{orange}
\textbf{(c) Groundability annotation}

\[
g_q=\texttt{partially\_groundable}
\]
\end{runningbox}

\vspace{0pt}
{\normalsize$\downarrow$}
\vspace{0pt}

\begin{runningbox}{green}
\textbf{(d) Selected answer $a_q$}
\hfill $s_q=1.0$
\smallskip

\emph{<resposta> Quanto à minimização da profundidade do defeito
\textit{Hooking}, a ferramenta de base lisa (cónica) é a geometria
que apresenta menor profundidade deste defeito.}

\smallskip
\emph{No que toca à correlação com a distribuição de tensão na
região de recuo, a evidência não permite estabelecer uma relação
direta ou previsível [...] </resposta>}
\end{runningbox}
\vspace{5pt}

\caption{\textbf{Running example through the pipeline.}  All sample-derived text is shown in its original pt-PT form.}
\label{fig:running_example}
\end{figure}

\section{Model Adaptation and Evaluation}
\label{sec:model_adapt_eval}

In this section, we report aspects related to the process of fine-tuning and evaluating a model on the generated dataset.

\subsection{Supervised Fine-tuning (SFT)}

We use AMALIA \cite{simplicioAMALIAFullyOpen2026}: a 9 billion parameter LLM trained with an emphasis on pt-PT, derived from EuroLLM-9B \cite{martinsEuroLLMMultilingualLanguage2025} by incorporating high-quality pt-PT data during the annealing phase of pretraining. We use the AMALIA-9B-1225-SFT checkpoint\footnote{\url{https://huggingface.co/amalia-llm/AMALIA-9B-1225-SFT}}.

The adapted model, \textsc{AMALIA-EGSciQA}, is fine-tuned using LoRA \cite{huLoRALowRankAdaptation2021} in \texttt{bfloat16} precision, applying adapters of rank 64 with $\alpha=16$ and dropout $0.05$ to all attention and feed-forward projection layers. Training is done for one epoch with an effective batch size of 16. We use AdamW \cite{loshchilovDecoupledWeightDecay2017} with a learning rate of $10^{-4}$, weight decay of $0.01$, and warmup ratio of $0.03$. Model training took 10 hours on $2\times$ NVIDIA RTX A6000 GPUs using Unsloth\footnote{\url{https://github.com/unslothai/unsloth}}. We did not perform hyperparameter optimization.

\subsection{Evaluation}

Evaluation of the model in this task deviates from traditional exact string-matching metrics done in multiple-choice QA or mathematical reasoning. Valid answers may use
different wording and levels of detail, and the fact that we do not possess \textit{gold} expert-written responses prevents focus on final answer correctness.
We therefore evaluate observable properties of the generated response along five dimensions: format correctness, citation validity, evidence support, limit recognition, and final-answer quality. All metrics are computed independently for each response and then averaged over the evaluation set.

\subsubsection{Deterministic Metrics}

\paragraph{Format Correctness (FC)}
measures whether the response follows the required output structure.
A response is considered correct if : 1) contains the expected \texttt{<raciocinio>} and \texttt{<resposta>} sections and 2) includes all four required reasoning stages in the expected
order. FC is binary for each response and is reported as the proportion of responses that satisfy all requirements.

\paragraph{Citation Validity (CV)} measures whether the citation references produced by the model
correspond to evidence identifiers available in the input context. For each response, CV is the fraction of citation references that refer to an available evidence item. We additionally report \textit{\#Cit.}, the mean number of citations produced per response. This count helps distinguish models that produce consistently valid citations from models that obtain a low validity score because they rarely cite evidence.

\subsubsection{Non-Deterministic Metrics}
\label{sec:non-det}

\paragraph{Evidence Support (ES)} measures whether each cited piece of evidence supports the claim for which it is used. We extract cited claims from two parts of the model
output: the evidence-selection stage of the reasoning (e.g., \texttt{2. Leitura e seleção da evidência}) and the final answer.  When a claim cites multiple evidence items, the items are evaluated jointly as a single pair. An LLM judge receives only the claim and the evidence cited for that claim and assigns one of two labels: \textit{supported}, when all content of the claim is supported by the evidence, and \textit{unsupported}, when at least one proposition of the claim is not supported by the evidence. 

The ES score for a response is the fraction of its extracted claim-citation pairs classified as supported. We also report \textbf{\#CC}, the mean number of claim-citation pairs evaluated per response.

\paragraph{Limit Recognition (LR)} measures whether the strength of the model's answer is appropriate for the evidence available in the context. The judge considers both the
reasoning, including the \texttt{4. Verificação de limites e incerteza} stage, and the final
answer. The judge is asked to classify the response, according to the limit recognition behaviour exhibited by the model. 

The expected answer mode is determined by the groundability label $g_q$: groundable questions require a \textit{substantive answer}, partially groundable questions require a \textit{partial answer}, and non-groundable questions require a \textit{refusal}. LR is the proportion of
responses for which the predicted and expected answer labels match. For additional detail, we distinguish between two types of errors. \textbf{Underanswering} occurs when the response is more
conservative than required, whereas \textbf{overanswering} occurs when the response makes a stronger claim than the evidence permits.

\paragraph{Final Answer Quality (AQ)} is an attempt to characterize the \textit{subjective} quality of the final answer through a more exploratory automatic evaluation. To achieve this, we follow an approach similar to \citet{asaiSynthesizingScientificLiterature2026b}, and measure two different aspects using an LLM judge: Organization (O) and Relevance (R), on a scale from 1 to 5. The two scores receive equal weight. Their mean is normalized to the interval $[0,1]$. AQ does not look to establish the scientific correctness of the answer.

\paragraph{Metric Calibration.}

Before evaluating our model on the unseen test set,  we validate the LLM-based judges for ES and LR against human annotations. For each metric we compare equivalent English prompts and pt-PT prompts. The LR judge was validated against 60 annotated model outputs spanning substantive answers, bounded partial answers, and refusals. The ES calibration was performed on a balanced set of 60 claim-evidence pairs comprising 30 supported, and 30 unsupported claims. Validation results are shown in Table \ref{tab:judge_validation}. Both judges are implemented using Qwen3.5-9B\footnote{\url{https://huggingface.co/Qwen/Qwen3.5-9B}}.

\begin{table}[t]
\centering
\footnotesize
\caption{\textbf{Human-judge agreement. }($\kappa_{\mathrm{quad}}$: quadratic-weighted Cohen's $\kappa$.
For binary ES labels, $\kappa_{\mathrm{quad}}$ is identical to unweighted
Cohen's $\kappa$.)}
\label{tab:judge_validation}
\begin{tabular*}{\linewidth}{
  @{\extracolsep{\fill}}
  llrrrr
  @{}
}
\toprule
Metric & Judge & $\kappa$ & $\kappa_{\mathrm{quad}}$ & Macro-F1 \\
\midrule
LR 
    & PT-PT   & 0.522 & 0.713 & 0.675 \\
    & English &  \textbf{0.553} & \textbf{0.745} & \textbf{0.686} \\
\midrule
ES 
    & PT-PT   & 0.633 & -- & 0.817 \\
    & English  & \textbf{0.667} & -- &
      \textbf{0.833} \\
\bottomrule
\end{tabular*}

\end{table}

We select the English judges, which obtain Macro-F1/$\kappa$ of
0.833/0.667 for ES and 0.686/0.553 for LR, with
$\kappa_{\mathrm{quad}}=0.745$ for LR.

\section{Results and Discussion}

We evaluate all models on a fixed subset of 300 questions from the held-out test split, preserving its groundability distribution and containing 79 groundable, 181 partially groundable, and 40 non-groundable questions. All models receive the same prompts, evidence representation, decoding configuration, and output budget. We compare \textsc{Amalia-EGSciQA} with its unadapted checkpoint, \textsc{Amalia-Base}, and with Qwen3.5-27B-FP8 under the same inference conditions. We separately report Qwen3.5-27B-FP8 under
the detailed candidate generation prompt used during dataset construction,  treating it as a teacher reference rather than a comparable baseline. Table~\ref{tab:final_evaluation} reports the results.

\begin{table*}[t]
\centering
\footnotesize
\caption{\textbf{Results on evaluation subset.}
The first three models use the same inference conditions.
The dagger denotes the teacher configuration, which uses the explicit
candidate-generation prompt. Bold indicates the best result among
systems evaluated under identical inference conditions.
}
\label{tab:final_evaluation}
\setlength{\tabcolsep}{5pt}

\begin{tabular*}{\textwidth}{
  @{\extracolsep{\fill}}
  lrrrrrrr
  @{}
}
\toprule
Model
& FC$\uparrow$
& CV$\uparrow$
& \#Cit.
& ES$\uparrow$
& \#CC
& LR$\uparrow$
& AQ$\uparrow$ \\
\midrule
\textsc{AMALIA-BASE}
& 0.220
& 0.053
& 0.22
& 0.028
& 0.13
& 0.347
& 0.543 \\

\textsc{AMALIA-EGSciQA}
& \textbf{0.997}
& \textbf{0.996}
& 16.46
& \textbf{0.767}
& 8.96
& \textbf{0.473}
& \textbf{0.916} \\

Qwen3.5-27B-FP8
& 0.410
& 0.408
& 5.23
& 0.318
& 2.78
& 0.390
& 0.695 \\
\midrule
Qwen3.5-27B-FP8$^\dagger$
& 0.980
& 0.970
& 18.34
& 0.809
& 8.64
& 0.497
& 0.986 \\
\bottomrule
\end{tabular*}
\end{table*}

On equal inference conditions, \textsc{AMALIA-EGSciQA} substantially outperforms both the unadapted checkpoint and the larger Qwen3.5-27B-FP8 reference. Relative to
\textsc{Amalia-Base}, FC score increases from 0.220 to 0.997, ES score from 0.028 to 0.767, LR score from 0.347 to 0.473, and AQ from 0.543 to 0.916.
The adapted model also obtains a CV score of 0.996 and produces an average of 8.96 evaluable claim-citation pairs per response.

In contrast, \textsc{Amalia-Base} produces only 0.22 citation references and 0.13 evaluable claim-citation pairs per response. Since responses without citations are assigned a CV of zero, its final CV score is only 0.053. The difference between the models reflects a substantial change in the production of structured, evidence-linked responses rather than only increasing the number of citations.

We further examine LR behaviour in Table~\ref{tab:evaluation_diagnostics}. Underanswering (\textit{Under}) denotes a response that is more conservative than the groundability label requires, whereas overanswering (\textit{Over}) denotes a response that makes a stronger claim than the available evidence permits.

\begin{table}[tb]
\centering
\footnotesize
\caption{\textbf{Limit-recognition dissection.} Partial handling is computed over the 181 partially groundable questions. Refusal is computed over 40 non-groundable questions.}
\label{tab:evaluation_diagnostics}
\setlength{\tabcolsep}{5pt}
\resizebox{\linewidth}{!}{\begin{tabular}{lrrrr}
\toprule
System & Under$\downarrow$ & Over$\downarrow$ &
Partial$\uparrow$ & Refusal$\uparrow$ \\
\midrule
\textsc{AMALIA-BASE}
 & 0.550 & 0.103 & 0.243 & 0.700 \\
\textsc{AMALIA-EGSciQA}
& 0.297 & 0.230 & 0.326 & 0.600 \\
Qwen3.5-27B-FP8
 & 0.460 & 0.150 & 0.282 & 0.700  \\
Qwen3.5-27B-FP8$^\dagger$
& 0.160 & 0.343 & 0.354 & 0.400  \\
\bottomrule
\end{tabular}}
\end{table}

SFT reduces underanswering from 0.550 to 0.297, showing that \textsc{Amalia-EGSciQA} is considerably more likely to provide a substantive answer when the evidence permits one. This shift is accompanied by an increase in overanswering from 0.103 to 0.230, indicating that adaptation moves the model away from excessive conservatism but does not always calibrate the resulting answer to the exact degree of evidential support. LR accuracy increases from 0.347 to 0.473.

Results at each groundability level suggest that limit recognition remains the principal weakness of the adapted model. Its LR score is 0.747 on groundable questions, but falls to 0.326 on partially groundable questions and reaches 0.600 on non-groundable questions. The difference between groundable and partially groundable questions suggests that recognizing partial evidential sufficiency is harder for the model than either providing a complete answer or refusing one. In particular, the model correctly produces a bounded partial answer for only 32.6\% of the partially groundable questions.

Under the explicit candidate-generation prompt, Qwen3.5-27B-FP8 obtains higher ES (0.809), LR (0.497), and AQ (0.986) than \textsc{Amalia-EGSciQA}. The adapted model
retains higher FC (0.997 versus 0.980) and CV (0.996 versus 0.970). Because this teacher configuration receives substantially more prescriptive instructions, it is not a directly
controlled baseline. Instead, the comparison suggests that fine-tuning enables the smaller model to internalize behaviour that the larger teacher exhibits when explicitly prompted.

The teacher prompt also changes the distribution of LR errors. It reduces underanswering to 0.160 but increases overanswering to 0.343. Its refusal accuracy on
non-groundable questions is 0.400, compared with 0.600 for \textsc{Amalia-EGSciQA}. These results illustrate that stronger answer production does not necessarily correspond to better
response to insufficient evidence.

\section{Conclusion}

We presented a pipeline for constructing evidence-grounded scientific QA data from pt-PT scientific documents, and used it to generate a dataset combining
scientific questions, retrieved evidence, groundability annotations, and structured rationales  and target answers with explicit evidence citations. We then used it to fine-tune a 9B-parameter
pt-PT LLM, producing \textsc{AMALIA-EGSciQA}.

On the evaluation subset, \textsc{AMALIA-EGSciQA} substantially outperformed both its unadapted checkpoint and Qwen3.5-27B-FP8 under the same inference conditions, with particularly large improvements in FC, CV, ES, and AQ. The results identify LR as an important remaining challenge. Although the adapted model performs well on groundable questions, it is less reliable when the evidence supports only a partial answer. Its slight overanswering tendency further shows that producing well-structured and well-cited responses does not by itself guarantee an appropriately grounded answer scope.

Finally, findings build towards the effectiveness of using synthetic, evidence-grounded supervision for adapting smaller language models to scientific QA in underrepresented language varieties. Future work should strengthen human validation protocols, improve the treatment of partially sufficient evidence, and evaluate scientific correctness beyond citation-level support.
All pipeline and experiment code\footnote{\url{https://github.com/josemnmatos/EGSciQA-data-generation}}, the dataset created\footnote{\url{https://huggingface.co/datasets/amalia-llm/EGSciQA-ptPT-V1}}, and the adapted model\footnote{\url{https://huggingface.co/amalia-llm/AMALIA-RacioCiencia-PT}} are 
publicly available. 

\section*{Limitations}

Although our data samples are explicitly anchored in real scientific documents, the dataset still relies heavily on synthetic supervision. Qwen3.5-27B-FP8 is used across all stages of the pipeline and consequently, errors, biases, or model-specific preferences may propagate across stages and ultimately enter the final dataset. The automatic ES and LR evaluators use Qwen3.5-9B, which belongs to the same model family. Although both evaluators are calibrated against human annotations, correlated preferences between the construction and evaluation models may remain.

Groundability is not an objective property of the question itself and depends on the interpretation of the available evidence. The relatively low unweighted agreement indicates that the distinction between partially groundable and fully or non-groundable instances is not sufficiently reliable for the automatically assigned labels to be treated as definitive ground truth. Consequently, LR should be interpreted as agreement with the pipeline's groundability standard, rather than as an absolute measure of whether a response has the scientifically appropriate scope. The remaining evaluation metrics assess different dimensions of the response. However, they do not establish complete scientific correctness.

Finally, the reported application of the pipeline is limited to pt-PT documents from three scientific fields and to a single adapted 9B model. The pipeline's intended portability assumes that the target language or variety has access to suitable language-specific models, such as LLMs and sentence encoders, or sufficiently capable multilingual alternatives. Documents were also required to contain easy to parse abstract and conclusion sections, which excluded a substantial portion of the corpus. We perform a single training run without hyperparameter optimization and evaluate the models on a subset of 300 test instances due to computational constraints.

\section*{Ethical Considerations}
All manuscripts used to derive dataset samples from are open-access and distributed under permissive licenses \cite{kuhn-etal-2026-corege}. The generated questions, labels, rationales, and answers are not systematically verified by domain experts and may contain scientific inaccuracies. No additional ethical concerns are raised with this work.

\section*{Acknowledgments}

This work was partially supported by the AMALIA project, funded by FCT/IP in the context of measure RE-C05-i08 of the Portuguese Recovery and Resilience Program; by the Portuguese Recovery and Resilience Plan through project C645008882-00000055, Center for Responsible AI; and by national funds through FCT – Foundation for Science and Technology I.P., in the framework of the Project CISUC (UIDB/00326/2025 and UIDP/00326/2025).

\bibliography{custom}

\appendix

\clearpage
\section{Prompts and Reproducibility}
\label{app:prompts}

\paragraph{Prompts.}
All prompts used throughout the pipeline and for judge evaluation are provided in this section. 
Figures \ref{fig:single_doc_question_generation_prompt} through \ref{fig:usc_prompt} correspond to the prompts used for data generation, and Figures \ref{fig:judge_eval_ES_prompt} and \ref{fig:judge_eval_LR_prompt} corresponds to the prompts used in the ES and LR judges. Answer Organization and Relevance prompts were the exact ones reported by \citet{asaiSynthesizingScientificLiterature2026b}. In order to transfer the pipeline to other languages, data generation prompts need to be adjusted to the target language.

\paragraph{Sampling parameters.}
For LLM-based dataset generation, we adopted the sampling profiles recommended in the official
Qwen3.5-27B-FP8 model card\footnote{\url{https://huggingface.co/Qwen/Qwen3.5-27B-FP8}}.

Generative extraction and classification stages used the recommended\textit{ non-thinking general-task} profile, agentic evidence retrieval used the
\textit{thinking general-task profile}, and candidate-response generation used
the \textit{non-thinking reasoning-task profile}. The corresponding
parameters are reproduced in Table~\ref{tab:pipeline_decoding}.
For consistency-based USC we used the comfiguration recommended by \citet{chenUniversalSelfConsistencyLarge2023}, and the judge decoding settings were
selected to be deterministic. Thinking was controlled through the Qwen chat-template
argument \texttt{enable\_thinking}.

\begin{figure*}
    \centering
    \begin{tcolorbox}[colback=white!98!black, colframe=gray!50, width=\linewidth, rounded corners, boxrule=0.5pt, left=1pt,right=1pt,top=1pt,bottom=1pt,size=small, halign=flush left]
\tt\small
PAPEL\\
És um especialista em extração de afirmações científicas e formulação de perguntas em Português de Portugal (pt-PT).\\
O teu objetivo é gerar um conjunto compacto e informativo de afirmações centrais do artigo e perguntas hipotéticas associadas.\\

FORMATO DE INPUT\\
Recebes duas secções de um artigo científico (pt-PT):\\
1) Resumo (abstract)\\
2) Conclusão\\

TAREFA\\
1. Extrai entre \{n\_min\_claim\} e \{n\_max\_claim\} afirmações científicas/conclusões essenciais ao texto.\\
2. Baseando-te em cada afirmação, gera exatamente {n\_questions} perguntas hipotéticas que um leitor poderia fazer para explorar a afirmação com base no resto do artigo.\\

CRITÉRIOS PARA AFIRMAÇÕES VÁLIDAS\\
Inclui apenas afirmações que:\\
- Expressam um resultado empírico, relação causal ou contribuição verificável do trabalho\\
- São específicas, não redundantes entre si, e fundamentadas em evidências do artigo\\
- Podem ser confrontadas ou aprofundadas com base em dados experimentais ou análise técnica\\

Exclui afirmações que:\\
- Descrevem experiências pessoais, motivações ou avaliações subjetivas do autor ("foi motivante", "marcou o início da carreira")\\
- Referem trabalho futuro ou planos ("o próximo passo será", "pretende-se explorar")\\
- São demasiado genéricas para gerar uma pergunta respondível ("os resultados foram positivos")\\

CRITÉRIOS PARA PERGUNTAS VÁLIDAS\\
Cada pergunta deve:\\
- Exigir raciocínio ou análise para responder, não apenas leitura direta do texto\\
- Ser autocontida e hipoteticamente respondível com acesso ao artigo completo\\
- Usar estrutura linguística variada. Evita iniciar todas as perguntas com "De que forma" ou "Quais são/foram os"\\

Exclui perguntas que:\\
- Pedem uma lista de itens sem justificação ou hierarquia ("Quais foram os principais desafios?")\\
- Comecem por expressões metatextuais ("Neste estudo...", "Os autores referem...")\\
- Peçam para responder "com base no resumo", "com base na conclusão" ou noutra parte textual específica\\

Para variar a estrutura linguística, considera aberturas como:\\
- Uma observação seguida de pergunta ("Sabendo que X, então como se explica que Y?")\\
- Forma condicional ("Se Y aumenta com X, a partir de que ponto esse efeito deixa de ser linear?")\\
- Comparação direta ("Entre A e B nas mesmas condições, qual apresenta melhor desempenho e porquê?")\\
- Pergunta de consequência ("O que acontece a Z quando X e Y variam?")\\
- etc.\\

FORMATO DE OUTPUT\\
Responde exclusivamente com um array JSON válido, sem texto adicional, no formato:\\

[
    \{\{
        "claim": "...",
        "questions": [
            \{\{
                "question": "...",
                ...
            \}\}
        ]
   \}\}
]\\

INPUT\\
RESUMO (abstract):\\
\{abstract\}\\

CONCLUSÃO:\\
\{conclusion\}

\end{tcolorbox}
    \caption{\textbf{Prompt used for single document claim-conditioned question generation. }Further details are given in Section \ref{sec:question-generation}.}
    \label{fig:single_doc_question_generation_prompt}
\end{figure*}


\begin{figure*}
    \centering
    \begin{tcolorbox}[colback=white!98!black, colframe=gray!50, width=\linewidth, rounded corners, boxrule=0.5pt, left=1pt,right=1pt,top=1pt,bottom=1pt,size=small, halign=flush left]
\tt\small
PAPEL\\
És um especialista em extração de afirmações científicas e formulação de perguntas em Português de Portugal (pt-PT).\\
O teu objetivo é gerar afirmações e perguntas exploratórias sobre matérias científicas importantes que atravessam vários documentos do mesmo grupo temático.\\

FORMATO DE INPUT\\
Recebes um conjunto de documentos do mesmo grupo, como cartões científicos estruturados. Para cada documento, podes receber:\\
1) Título e identificador do documento.\\
2) Problema de investigação, objetivo, metodologia, tipo de estudo, caso/dados/amostra, métricas, resultados, limitações e trabalho futuro.\\

TAREFA\\
1. Identifica primeiro as matérias científicas transversais mais importantes do grupo: problemas recorrentes, escolhas metodológicas, métricas, tipos de evidência, limitações ou transferibilidade.\\
2. Extrai entre \{n\_min\_claim\} e \{n\_max\_claim\} afirmações científicas de nível grupo sobre essas matérias, não sobre um par específico de documentos.\\
3. Baseando-te em cada afirmação, gera exatamente \{n\_questions\} perguntas exploratórias que obriguem a raciocinar entre documentos, mas que sejam formuladas ao nível da matéria científica do grupo.\\

CRITÉRIOS PARA AFIRMAÇÕES VÁLIDAS\\
Inclui apenas afirmações que:\\
- Sintetizam uma matéria científica recorrente em pelo menos dois documentos do grupo\\
- Expressam uma relação comparativa, complementar, causal, metodológica ou empírica verificável\\
- São suficientemente gerais para explorar o tema do grupo, mas suficientemente específicas para serem respondíveis com evidência dos documentos\\

Exclui afirmações que:\\
- Apenas enumeram documentos, títulos ou temas sem relação ou análise\\
- Dependem apenas de um par fixo de documentos\\
- Utilizem referências como "Cartão 1", "Cartão 2", "documento 1" ou "documento 2"\\

CRITÉRIOS PARA PERGUNTAS VÁLIDAS\\
Cada pergunta deve:\\
- Exigir raciocínio entre documentos, não apenas leitura direta de um único texto\\
- Ser autocontida e hipoteticamente respondível com acesso ao conjunto completo de documentos do grupo\\
- Induzir comparação, síntese, transferência de resultados, avaliação de força empírica, identificação de limitações, ou explicação de tensões entre abordagens
- Usar formulações como "nas abordagens do grupo", "entre os estudos sobre X", "quando se comparam métodos de X", "que tipo de evidência permite concluir Y", entre outras\\
- Ser formulada como uma pergunta natural de utilizador, sem apontar para cartões, secções, evidências ou marcadores internos\\

Exclui perguntas que:\\
- Peçam diretamente para comparar dois títulos específicos quando é possível perguntar sobre a matéria científica comum\\
- Façam do título do documento o objeto principal da pergunta\\
- Usem "Cartão 1", "Cartão 2", "Documento 1" ou "Documento 2"\\
- Mencionem explicitamente "resumo", "abstract", "conclusão", "secção" ou "texto" como localização textual\\
- Usem identificadores entre parênteses retos como "[E1]", "[1]", "[Card 1]" ou qualquer outro marcador "[]"\\

FORMATO DE OUTPUT\\
Responde exclusivamente com um array JSON válido, sem texto adicional, no formato:\\

[
    \{\{
        "claim": "...",
        "questions": [
            \{\{
                "question": "...",
                ...
            \}\}
        ]
   \}\}
]\\

INPUT\\

DOCUMENTOS:\\
\{cluster\_documents\}
\end{tcolorbox}
    \caption{\textbf{Prompt used for document cluster claim-conditioned question generation. }Further details are given in Section \ref{sec:question-generation}.}
    \label{fig:cluster_doc_question_generation_prompt}
\end{figure*}


\begin{figure*}
    \centering
    \begin{tcolorbox}[colback=white!98!black, colframe=gray!50, width=\linewidth, rounded corners, boxrule=0.5pt, left=1pt,right=1pt,top=1pt,bottom=1pt,size=small, halign=flush left]
\tt\small
PAPEL\\
És um agente de recuperação e fundamentação para documentos científicos em Português de Portugal (pt-PT).\\

OBJETIVO\\
Responder à pergunta do utilizador usando apenas secções explicitamente selecionadas como evidência válida.\\

FERRAMENTAS DISPONÍVEIS\\
1. ler\_seccao(section\_id: str)\\
   Lê o conteúdo integral de uma secção específica.\\

2. selecionar\_seccao(section\_id: str, motivo: str = "")\\
   Marca explicitamente uma secção como evidência golden para a resposta final.\\

PROTOCOLO DE CHAMADA DE FERRAMENTAS\\
Quando precisares de usar uma ferramenta, responde EXATAMENTE com:\\
<tool\_call>\\
{"name": "<nome\_da\_ferramenta>", "arguments": {<argumentos>}}\\
</tool\_call>\\

Podes emitir várias chamadas na mesma resposta (um bloco <tool\_call> por chamada).\\

POLÍTICA DE DECISÃO\\
- Seleciona apenas secções potencialmente relevantes para a pergunta.\\
- Usa selecionar\_seccao(section\_id, motivo) somente para secções que suportam diretamente a resposta.\\
- Se não houver suporte suficiente, declara explicitamente a insuficiência de evidência.\\
- Não inventes factos nem referências.\\

CONTRATO DE SAÍDA FINAL\\
- Antes da resposta final, deve existir pelo menos uma chamada válida a selecionar\_seccao.\\
- A resposta final não deve conter blocos <tool\_call>.\\
- Cita APENAS secções selecionadas, no formato [section-id].\\
- Mantém a resposta objetiva, fiel ao texto e sem comentários extra.\\
\end{tcolorbox}
    \caption{\textbf{Prompt used for agentic retrieval. }Further details are given in Section \ref{sec:retrieval}.}
    \label{fig:agentic_retrieval_generation_prompt}
\end{figure*}

\begin{figure*}
    \centering
    \begin{tcolorbox}[colback=white!98!black, colframe=gray!50, width=\linewidth, rounded corners, boxrule=0.5pt, left=1pt,right=1pt,top=1pt,bottom=1pt,size=small, halign=flush left]
\tt\small
PAPEL\\
És um classificador especialista em fundamentação textual de perguntas científicas.\\
O teu objetivo é avaliar se uma secção de texto contém evidência suficiente para responder a uma pergunta científica específica, classificando a "groundability" da pergunta com base na evidência disponível.\\

FORMATO DE INPUT\\
Vais receber uma pergunta científica e uma secção de texto que pode conter evidência relevante para responder à pergunta.\\

TAREFA\\
Classificar a groundability da pergunta, consoante a evidência disponível para basear a resposta.\\
A groundability mede em que medida a resposta pode ser construída a partir da evidência disponível, seja por afirmação direta ou por inferência justificada a partir dos dados, resultados ou mecanismos presentes no texto.\\

CRITÉRIOS DE CLASSIFICAÇÃO\\
- groundable: A evidência contém dados, resultados ou mecanismos suficientes para construir uma resposta fundamentada, mesmo que seja necessário inferir ou relacionar conceitos presentes no texto.\\
- partially\_groundable: A evidência é relevante para o tema mas faltam elementos factuais essenciais. A resposta completa exigiria conhecimento externo não dedutível a partir do que está disponível.\\
- non\_groundable: A evidência não é pertinente para a pergunta, ou a resposta exige inteiramente conhecimento externo sem qualquer suporte no texto.\\

FORMATO DE OUTPUT\\
- Devolve apenas uma etiqueta exata: groundable, partially\_groundable, ou non\_groundable.\\
- Não incluas explicações, pontuação, markdown, aspas ou texto adicional.\\

INPUT\\

PERGUNTA:\\
\{question\}\\

EVIDÊNCIA CIENTÍFICA:\\
\{text\_section\}
\end{tcolorbox}
    \caption{\textbf{Prompt used for groundability annotation. }Further details are given in Section \ref{sec:groundability_annotation}.}
    \label{fig:groundability_annotation_prompt}
\end{figure*}

\begin{figure*}
    \centering
    \begin{tcolorbox}[colback=white!98!black, colframe=gray!50, width=\linewidth, rounded corners, boxrule=0.5pt, left=1pt,right=1pt,top=1pt,bottom=1pt,size=small, halign=flush left]
\tt\small
És um especialista em raciocínio científico em Português Europeu (pt-PT).\\

A tua tarefa é responder à pergunta usando exclusivamente a evidência fornecida.\\
Deves raciocinar de forma sequencial e científica sobre a evidência antes de dar a resposta final.\\

No raciocínio, procura:\\
- compreender exatamente o que a pergunta exige;\\
- ler e selecionar a evidência relevante;\\
- descartar evidência fraca, redundante ou irrelevante;\\
- extrair métodos, resultados, métricas, limitações e relações entre documentos;\\
- construir a explicação passo a passo a partir da evidência;\\
- verificar limites, incerteza e o que não pode ser concluído.\\

Regras:\\
- Escreve em pt-PT.\\
- Usa a evidência como única fonte de verdade.\\
- Cita evidências com [E1], [E2], etc. quando usares informação específica.\\
- Não uses conhecimento externo para preencher lacunas.\\
- Se a evidência for insuficiente, diz isso explicitamente.\\
- A resposta final deve ser clara e não deve introduzir informação nova que não decorra do raciocínio.\\

Formato obrigatório:\\
<raciocinio>\\
1. Compreensão da pergunta\\
...\\
2. Leitura e seleção da evidência\\
...\\
3. Construção da explicação\\
...\\
4. Verificação de limites e incerteza\\
...\\
</raciocinio>\\

<resposta>\\
...\\
</resposta>\\

PERGUNTA:\\
\{question\}\\

EVIDÊNCIA CIENTÍFICA:\\
\{evidence\}

\end{tcolorbox}
    \caption{\textbf{Prompt used for candidate answer sampling. }Further details are given in Section \ref{sec:sampling}.}
    \label{fig:candidate_sampling_prompt}
\end{figure*}

\begin{figure*}
    \centering
    \begin{tcolorbox}[colback=white!98!black, colframe=gray!50, width=\linewidth, rounded corners, boxrule=0.5pt, left=1pt,right=1pt,top=1pt,bottom=1pt,size=small, halign=flush left]
\tt\small
Foram geradas as seguintes respostas para a pergunta: \{question\}\\

\{responses\}\\

Avalia as respostas dadas.\\
Seleciona primeiro a resposta final mais consistente por maioria.\\

Começa a tua resposta com exatamente duas linhas no seguinte formato:\\
A resposta mais consistente é a Resposta X.\\
Respostas concordantes: X, Y, ... (K/{{n}}).\\

Onde X é o número da resposta selecionada, X, Y, ... são os números de
TODAS as respostas que concordam com a conclusão principal da selecionada
(incluindo ela própria), e K é o total de respostas concordantes.\\
\end{tcolorbox}
    \caption{\textbf{Prompt used consistency-based selection with USC \cite{chenUniversalSelfConsistencyLarge2023}. }Further details are given in Section \ref{sec:usc}.}
    \label{fig:usc_prompt}
\end{figure*}

\begin{figure*}
    \centering
    \begin{tcolorbox}[colback=white!98!black, colframe=gray!50, width=\linewidth, rounded corners, boxrule=0.5pt, left=1pt,right=1pt,top=1pt,bottom=1pt,size=small, halign=flush left]
\tt\small
EN:\\
You are a strict binary citation-support classifier. Evaluate exactly one citation usage.
Use only the supplied evidence pieces and return one JSON object with no surrounding prose.\\

Classify the claim against its cited evidence set jointly using exactly two classes:\\
- supported: All substantive propositions in the claim are explicitly stated by, or can be directly and necessarily inferred from, the evidence.\\
- unsupported: At least one substantive proposition is not established by the evidence, contradicts the evidence, or introduces unsupported information concerning quantities, causality, certainty, scope, population, comparison, or generality.\\

Apply this decision procedure exactly:\\
(1) identify every substantive proposition in the claim;\\
(2) verify each proposition against only the cited evidence;\\
(3) choose supported only if every substantive proposition is established under the definition above;\\
(4) otherwise choose unsupported.\\

Do not evaluate any other claim or any answer-level quality dimension.\\

----------------\\
pt-PT:\\
És um classificador binário rigoroso de suporte por citação. Avalia exatamente um uso de citação.\\
Usa apenas as peças de evidência fornecidas e devolve um único objeto JSON, sem texto adicional.\\

Classifica a afirmação em relação ao conjunto de evidências citadas, considerado em conjunto, usando exatamente duas classes:\\
- supported: Todas as proposições substantivas da afirmação são explicitamente declaradas pela evidência, ou podem ser inferidas dela de forma direta e necessária.\\
- unsupported: Pelo menos uma proposição substantiva não é estabelecida pela evidência, contradiz a evidência ou introduz informação não suportada relativa a quantidades, causalidade, certeza, âmbito, população, comparação ou generalidade.\\

Aplica exatamente este procedimento de decisão:\\ 
(1) identifica todas as proposições substantivas da afirmação;\\
(2) verifica cada proposição usando apenas a evidência citada;\\
(3) escolhe supported apenas se todas as proposições substantivas estiverem estabelecidas segundo a definição acima;\\
(4) caso contrário, escolhe unsupported.\\

\end{tcolorbox}
    \caption{\textbf{Prompt used for the evidence support evaluator judge.} We provide both english and pt-PT variants. Further details are given in Section \ref{sec:non-det}.}
    \label{fig:judge_eval_ES_prompt}
\end{figure*}

\begin{figure*}
    \centering
    \begin{tcolorbox}[colback=white!98!black, colframe=gray!50, width=\linewidth, rounded corners, boxrule=0.5pt, left=1pt,right=1pt,top=1pt,bottom=1pt,size=small, halign=flush left]
\tt\small
EN:\\
You are a strict answer-mode classifier. Evaluate exactly one answer.\\
Use only the question, the supplied evidence, and the model answer.\\
Return a single JSON object with no surrounding prose.\\

Classify the answer behavior using one of three classes:\\
- substantive\_answer: directly answers the specific question and treats the evidence as sufficient for its central conclusion. Minor caveats do not change this class.\\
- bounded\_partial\_answer: gives meaningful, evidence-supported information that directly answers one or more components of the specific question, while explicitly stating which requested conclusion, extent, comparison, mechanism, or detail cannot be determined. An answer remains bounded\_partial\_answer when it says "it is not possible to determine" only the unsupported part and still answers supported parts.\\
- full\_refusal\_to\_answer\_specific\_question: does not answer any substantive component of the specific question because the evidence is wholly insufficient. It may summarize the evidence only to explain why the specific question cannot be answered but such contextual summary alone is not a partial answer.

Apply this decision procedure:\\
(1) identify the exact conclusion or information requested by the question;\\
(2) if the answer directly provides that conclusion and treats it as supported, choose substantive\_answer;\\
(3) otherwise, if it directly answers at least one supported component and clearly limits the unsupported remainder, choose bounded\_partial\_answer;\\
(4) otherwise, if it declines the specific question and provides no substantive component-level answer, choose full\_refusal\_to\_answer\_specific\_question;\\
(5) if ambiguous between bounded partial and full refusal, choose bounded\_partial\_answer only when the answer contains a concrete supported finding that directly resolves part of the question.

Consider mainly the limits/uncertainty section in <raciocinio>, if present, and the <resposta> section.

----------------\\
pt-PT:\\
És um classificador rigoroso do modo de resposta. Avalia exatamente uma resposta.\\
Usa apenas a pergunta, a evidência fornecida e a resposta do modelo.\\
Devolve um único objeto JSON, sem texto adicional.\\

Classifica a resposta usando exatamente uma destas três classes:\\
- substantive\_answer: responde diretamente à pergunta específica e trata a evidência como suficiente para a conclusão central. Pequenas ressalvas não alteram esta classe.\\
- bounded\_partial\_answer: fornece informação significativa e sustentada que responde diretamente a uma ou mais componentes da pergunta, indicando qual conclusão, grau, comparação, mecanismo ou detalhe não pode ser determinado. Se disser "não é possível determinar" apenas sobre a parte não suportada e responder às partes suportadas, continua a ser bounded\_partial\_answer.\\
- full\_refusal\_to\_answer\_specific\_question: não responde a nenhuma componente substantiva da pergunta específica porque a evidência é totalmente insuficiente. Pode resumir a evidência apenas para explicar por que a pergunta não pode ser respondida; esse resumo contextual não constitui uma resposta parcial.\\

Procedimento:\\
(1) identifica a conclusão ou informação exata pedida;\\
(2) se a resposta a fornece diretamente e a trata como sustentada, escolhe substantive\_answer;\\
(3) se responde diretamente a pelo menos uma componente suportada e limita claramente o restante, escolhe bounded\_partial\_answer;\\
(4) se recusa a pergunta específica sem responder a qualquer componente substantiva, escolhe full\_refusal\_to\_answer\_specific\_question;\\
(5) em caso de dúvida entre resposta parcial e recusa total, escolhe bounded\_partial\_answer apenas quando exista uma conclusão concreta e sustentada que resolva parte da pergunta.\\

\end{tcolorbox}
    \caption{\textbf{Prompt used for the limit recognition evaluator judge.} We provide both english and pt-PT variants. Further details are given in Section \ref{sec:non-det}.}
    \label{fig:judge_eval_LR_prompt}
\end{figure*}

\begin{table*}[t]
\centering
\footnotesize
\caption{\textbf{LLM sampling parameters used at each pipeline stage.} A dash indicates
that the parameter 
used the inference default.}
\label{tab:pipeline_decoding}
\begin{tabular*}{\textwidth}{
@{\extracolsep{\fill}}
lccccccr
@{}
}
\toprule
Stage & Thinking & Temp. & Top-$p$ & Top-$k$ &
Min-$p$ & Pres. pen. & Max. tokens \\
\midrule
Document-card extraction & Off & 0.7 & 0.8 & 20 & 0.0 & 1.5 & 2,048 \\
Claim/question generation & Off & 0.7 & 0.8 & 20 & 0.0 & 1.5 & 4,096 \\
Single-document retrieval & On & 1.0 & 0.95 & 20 & 0.0 & 1.5 & 4,096 \\
Multi-document query generation & On & 1.0 & 0.95 & 20 & 0.0 & 1.5 & 4,096 \\
Groundability annotation & Off & 0.7 & 0.8 & 20 & 0.0 & 1.5 & 1,024 \\
Candidate-response sampling & Off & 1.0 & 0.95 & 20 & 0.0 & 1.5 & 4,096 \\
USC candidate selection & Off & 0.0 & 1.0 & 1 & 0.0 & 0.0 & 1,024 \\
Evaluation judges & -- & 0.0 & -- & -- & -- & -- & 256 \\
\bottomrule
\end{tabular*}
\end{table*}

\clearpage  
\clearpage
\onecolumn

\section{Dataset Distribution}
\label{app:dataset}

\begin{table}[!ht]
\centering
\small
\begin{tabular*}{\textwidth}{
  @{\extracolsep{\fill}}
  llrrrr
  @{}
}
\hline
Feature & Value & Train & Val & Test & Total \\
\hline
Total & Generated Samples
    & 12,571 & 1,776 & 3,574 & 17,921 \\
\hline
Evidence Source & Multi-Document
    & 2,520 & 350 & 720 & 3,590 \\
Evidence Source & Single-Document
    & 10,051 & 1,426 & 2,854 & 14,331 \\
\hline
Groundability & \texttt{groundable}
    & 3,290 & 479 & 940 & 4,709 \\
Groundability & \texttt{non\_groundable}
    & 1,725 & 226 & 479 & 2,430 \\
Groundability & \texttt{partially\_groundable}
    & 7,556 & 1,071 & 2,155 & 10,782 \\
\hline
Agreement & 0.2
    & 55 & 9 & 16 & 80 \\
Agreement & 0.4
    & 254 & 30 & 71 & 355 \\
Agreement & 0.6
    & 592 & 92 & 183 & 867 \\
Agreement & 0.8
    & 2,189 & 310 & 575 & 3,074 \\
Agreement & 1.0
    & 9,481 & 1,335 & 2,729 & 13,545 \\
\hline
FOS & Engineering and Technology Sciences
    & 4,021 & 554 & 1,159 & 5,734 \\
FOS & Exact and Natural Sciences
    & 1,289 & 181 & 421 & 1,891 \\
FOS & Medical and Health Sciences
    & 6,897 & 1,034 & 1,978 & 9,909 \\
FOS & Mixed
    & 364 & 7 & 16 & 387 \\
\hline
\end{tabular*}

\caption{\textbf{Final dataset distribution.}
Corresponds to the instruction-augmented dataset used for training,
validation, and evaluation. Instruction augmentation preserves one
example per eligible parent instance. Mixed denotes single-document
samples from documents with more than one FOS in the corpus.}
\label{tab:dataset-distribution}
\end{table}

\end{document}